\documentclass[letterpaper,journal]{IEEEtran}

\usepackage{amsmath,amsfonts}
\usepackage{algorithmic}
\usepackage{algorithm}
\usepackage{array}
\usepackage{cite}
\usepackage{bm}
\usepackage{textcomp}
\usepackage{stfloats}
\usepackage{verbatim}
\usepackage{graphicx}
\usepackage{wrapfig}
\usepackage{needspace}
\usepackage{placeins}
\usepackage{siunitx}
\usepackage{multirow,booktabs}
\usepackage{threeparttable}
\usepackage{xcolor}
\usepackage{url}
\usepackage[colorlinks,linkcolor=blue,anchorcolor=blue,citecolor=blue]{hyperref}
\usepackage{cleveref}

\crefname{figure}{Fig.}{Figs.}
\Crefname{figure}{Figure}{Figures}
\crefname{table}{Table}{Tables}
\Crefname{table}{Table}{Tables}
\crefname{equation}{Eq.}{Eqs.}
\Crefname{equation}{Equation}{Equations}
\crefname{section}{Section}{Sections}
\Crefname{section}{Section}{Sections}

\newcommand{\succrate}[1]{\qty{#1}{\percent}}
\newcommand{\bestsuccrate}[1]{{\bfseries\qty{#1}{\percent}}}

\title{ForceSteer: Force-Guided Noise and Compliance Steering for Real-World VLA Reinforcement Learning}

\author{Yuxuan Xiao, Changtong Chen, Yao Li, Shuai Shao, Weikai Shi, Zhimeng Zhao, Meng Wang, Ruoyu Pang, Jianmin Ji, and Yanyong Zhang\thanks{Yuxuan Xiao, Weikai Shi, and Jianmin Ji are with the Department of Computer Science and Technology, University of Science and Technology of China, Hefei, China. (e-mail: \{xiaoyx, shiweikai\}@mail.ustc.edu.cn, jianmin@ustc.edu.cn)}\thanks{Changtong Chen is with Southern Illinois University-Edwardsville, Department of Mechanical and Mechatronics Engineering (e-mail: chachen9961@outlook.com).}\thanks{Yao Li is with the School of Artificial Intelligence and Data Science, University of Science and Technology of China, Hefei, China, and also with the Suzhou Institute for Advanced Research, University of Science and Technology of China, Suzhou, China. (e-mail: zkdly@ustc.edu.cn).}\thanks{Shuai Shao and Yanyong Zhang are with the School of Artificial Intelligence and Data Science, University of Science and Technology of China, Hefei, China. (e-mail: shuais0410@mail.ustc.edu.cn, yanyongz@ustc.edu.cn)}\thanks{Zhimeng Zhao, Meng Wang, and Ruoyu Pang are with Tianyi Transportation Technology Co., Ltd. (e-mail: \{zhimeng.zhao, meng.wang, ruoyu.pang\}@tyjt-ai.com).}}

\begin{document}

\maketitle

\begin{abstract}
    Recent work leverages effective reinforcement learning (RL) strategies to further improve pretrained Vision-Language-Action (VLA) models by steering action noise.
    However, applying such approaches to contact-rich manipulation faces three practical challenges.
    First, vision-only noise steering lacks explicit force/torque feedback to capture fine-grained contact dynamics that are important for action noise initialization.
    Second, directly steering action noise across high-dimensional action spaces and temporal horizons leads to inefficient exploration.
    Third, low-frequency action chunk generation limits timely responses to high-frequency contact variations during execution.
    To address these challenges, we propose ForceSteer, a force-aware real-world RL framework that enhances pretrained VLA models through force-guided action noise steering and adaptive compliance control.
    Specifically, to determine how to steer VLA actions under varying contact conditions, ForceSteer incorporates recent force/torque history alongside visual and proprioceptive observations into the noise initialization.
    Moreover, to improve exploration efficiency, we introduce an autoregressive noise generation mechanism that decomposes high-dimensional latent noise into consecutive low-dimensional blocks.
    During execution, to enable timely responses to contact variations, we develop a force-adaptive compliance control strategy that dynamically adjusts action execution using high-frequency force feedback.
    Additionally, we design force-aware rewards that penalize excessive interaction forces, force fluctuations, and abrupt motions to encourage safe and stable contact behavior.
    Extensive real-robot experiments on diverse contact-rich manipulation tasks demonstrate that ForceSteer outperforms competing methods in task success rates while reducing peak interaction forces in assembly tasks.
\end{abstract}

\section{Introduction}
\label{sec:introduction}

\begin{figure*}[t]
    \centering
    \includegraphics[width=0.95\textwidth]{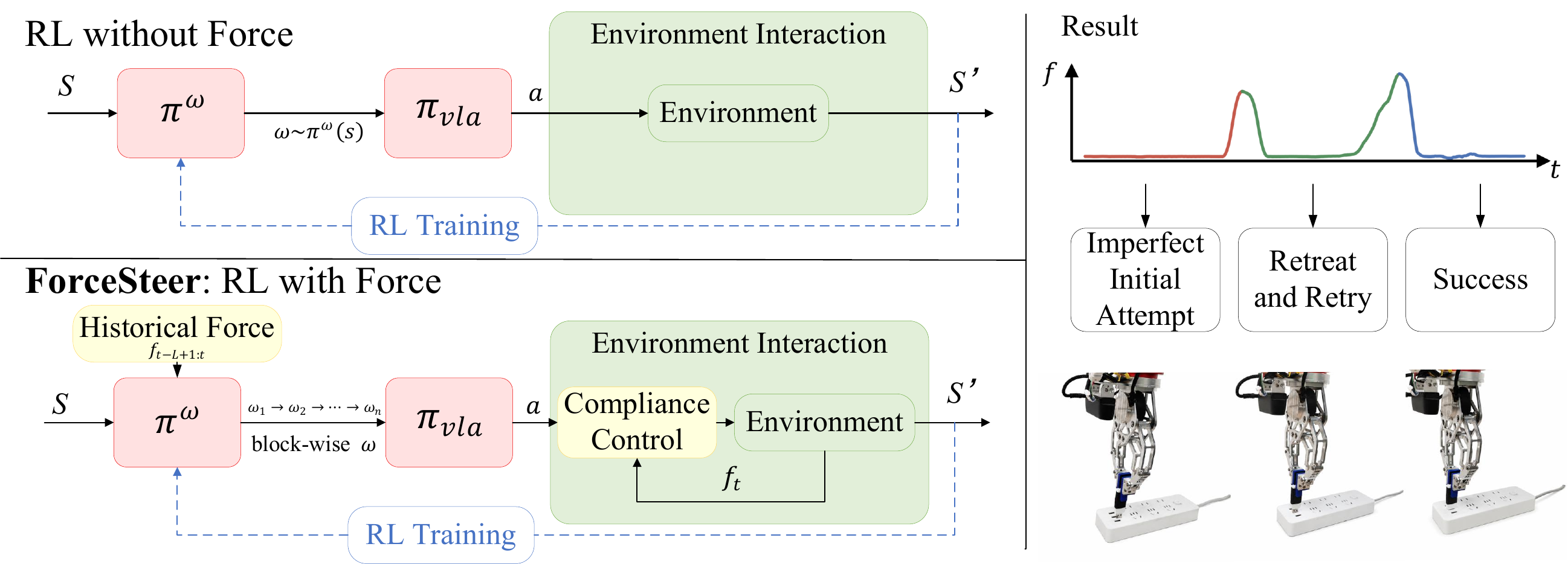}
    \caption{
        Overview of ForceSteer for force-aware real-world VLA reinforcement learning.
        In contact-rich manipulation, visual observations alone are often insufficient to capture fine-grained contact conditions, so the robot must use interaction feedback to adapt its actions during execution.
        ForceSteer addresses this by incorporating recent force/torque feedback into latent noise steering and compliance control, enabling the frozen VLA policy to be improved through lightweight reinforcement learning.
        The right panel visualizes the effect of force awareness: compared with vision-only steering, force-conditioned adaptation leads to more stable contact behavior and better regulated interaction forces during manipulation.
    }
    \label{fig:overview}
    \vspace{-0pt}
\end{figure*}

In recent years, Vision-Language-Action (VLA) models~\cite{black2024pi0, yu2025forcevla, zhang2025tavla} have emerged as a promising paradigm for general-purpose robotic manipulation.
However, their predominant reliance on imitation learning makes them heavily dependent on expert demonstrations and limits their ability to continuously improve through online interactions in real-world environments.
Reinforcement learning (RL) offers an effective way to enhance pretrained VLA models through trial-and-error interactions with the environment.
Nevertheless, directly fine-tuning VLA policies with RL~\cite{chen2025pirl} requires high computational costs.
Recent advances in diffusion policy steering~\cite{wagenmaker2025steering} enable efficient RL optimization in the real world by learning to steer the latent action noise while keeping the pretrained policy frozen.

Despite this progress, efficiently enhancing pretrained VLA models through real-world RL remains challenging for contact-rich manipulation tasks.
Unlike free-space motion, contact-rich tasks require both contact-aware action generation and timely responses to dynamic physical interactions.
Specifically, there are still three practical challenges.
First, existing vision-centric noise steering strategies lack explicit force/torque feedback to capture fine-grained contact dynamics, limiting their ability to generate appropriate action noise under different contact conditions.
Second, directly steering high-dimensional action noise across action spaces and temporal horizons makes RL exploration difficult, particularly under limited real-world interaction budgets.
Third, low-frequency action chunk generation cannot promptly respond to high-frequency contact variations, potentially resulting in delayed corrections and excessive interaction forces.

To address these challenges, we propose ForceSteer, a force-aware real-world RL method for flow-matching-based VLA models, as shown in~\cref{fig:overview}.
The key insight is to incorporate force feedback at both action generation and physical execution stages, as historical force observations provide contact cues for latent noise prediction, while high-frequency feedback enables timely action adaptation to contact dynamics.
Specifically, we first apply recent force/torque observations alongside visual and proprioceptive inputs to condition action noise initialization in VLA models.
This enables the steering policy to predict latent noise directions that better match the current contact state, facilitating contact-aware exploration in real-world RL.
Moreover, to improve exploration efficiency, we further introduce an autoregressive block-wise noise generation mechanism that decomposes high-dimensional noise sequences into consecutive low-dimensional blocks and predicts them progressively, preserving temporal dependencies while reducing per-step prediction complexity.
During execution, we incorporate compliance control to enable closed-loop action execution driven by high-frequency force feedback.
The compliance parameters are learned with reinforcement learning, allowing the controller to adaptively adjust compliance according to the current state and contact feedback across different manipulation stages.
Additionally, to constrain excessive interaction forces and suppress oscillatory compliance responses, we introduce force-aware rewards during training that penalize large contact forces and rapid force variations, thereby improving the safety, stability, and robustness of contact-rich manipulation.

We evaluate our method across multiple contact-rich tasks.
Experimental results show that our method consistently improves task success rates across all evaluated tasks, while reducing peak interaction forces on assembly tasks that require low contact force to avoid part damage.
In particular, compared with the base force-aware VLA models, it improves the success rate from \qty{47.3}{\percent} to \qty{81.3}{\percent}, validating its effectiveness in contact-rich manipulation.

To summarize, our contributions are as follows:
\begin{itemize}
    \item We propose ForceSteer, a force-aware real-world RL framework for flow-matching-based VLA models, integrating latent noise steering and dynamic compliance control to improve contact-rich manipulation while keeping the base VLA frozen.

    \item We develop a force-conditioned autoregressive noise generation mechanism that incorporates historical force feedback into noise initialization and progressively generates high-dimensional noise sequences through consecutive low-dimensional blocks, facilitating contact-aware and efficient RL exploration.

    \item We introduce RL-based force-adaptive compliance control with force-aware reward regularization to enable responsive and stable physical interactions. Extensive real-world experiments demonstrate improved task success rates and reduced peak interaction forces across contact-rich manipulation tasks.
\end{itemize}

\section{Related Work}

\textit{Behavior cloning models.}
ACT~\cite{zhao2023act} learns action chunks from demonstrations, while OpenVLA~\cite{kim2024openvla} predicts action tokens autoregressively.
The flow-matching VLA \(\pi_0\)~\cite{black2024pi0} generates continuous action chunks, and \(\pi_{0.5}\)~\cite{black2025pi05} extends it through heterogeneous co-training.
Contact-rich tasks also benefit from force and torque feedback when contact states are difficult to infer from vision~\cite{yang2023momaforce,liu2024forcemimic}.
ForceVLA~\cite{yu2025forcevla} incorporates force through a mixture of experts, while TA-VLA~\cite{zhang2025tavla} uses an auxiliary torque prediction objective.
FAVLA~\cite{li2026favla} couples low-frequency vision-language reasoning with high-frequency force-aware control.

\textit{Reinforcement learning.}
Reinforcement learning (RL) can refine manipulation policies through interaction~\cite{hu2024flare,rajeswaran2018learning}.
HIL-SERL~\cite{luo2025precise} combines demonstrations with online human corrections.
ConRFT~\cite{chen2025conrft} fine-tunes VLAs through offline and online RL, while \(\pi_\text{RL}\)~\cite{chen2025pirl} enables RL updates for flow-based VLAs by estimating action log-likelihoods.
RLT~\cite{xu2026rlt} trains lightweight actor--critic heads on a compact token from a pretrained VLA.
DSRL~\cite{wagenmaker2025steering} uses RL to steer a frozen policy through its latent noise.

\textit{Compliance control.}
Compliance control regulates robot--environment interaction forces during contact~\cite{zhang2023admittance,chen2023active,zhang2021variableimpedance,yang2022variable,zhang2024srlvic,huang2024adaptive}.
ACP~\cite{hou2025adaptive} learns compliance from demonstrations, while ImplicitRDP~\cite{chen2025implicitrdp} uses virtual targets to regularize a visuo-force diffusion policy.
RL has also been used to adapt impedance during constrained manipulation~\cite{martin-martin2019variable} and to predict compliance parameters for force control~\cite{beltran-hernandez2020learning}.

ForceSteer builds on latent noise steering by conditioning on force history and generating the noise sequence in consecutive low-dimensional blocks.
During execution of each VLA action chunk, ForceSteer uses force feedback to adapt compliance.

\section{Methods}
\label{sec:methods}

\begin{figure*}[t]
    \centering
    \includegraphics[width=0.9\textwidth]{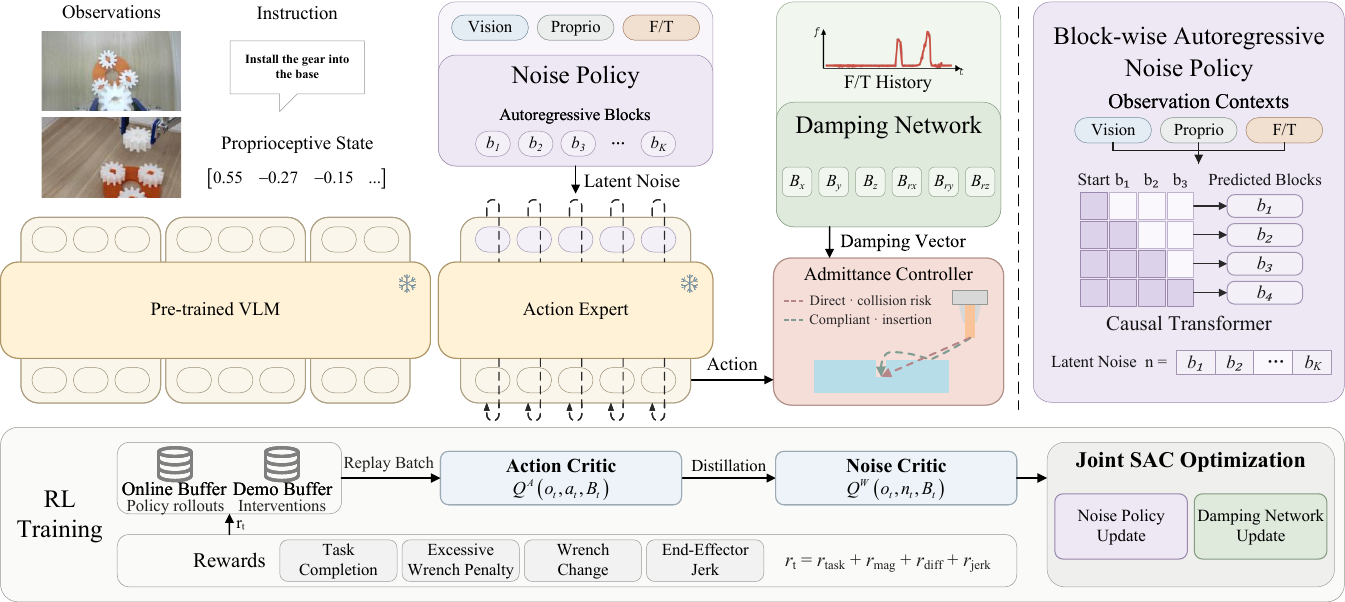}
    \caption{
        Overview of ForceSteer.
        Visual observations, proprioceptive states, and recent force/torque measurements are encoded as the context for an autoregressive noise model.
        A causal Transformer predicts latent noise blocks for the frozen flow-matching VLA generator, which maps the steered noise to a full action horizon before the current action chunk is executed.
        In parallel, the damping network uses the recent force/torque history to predict a 6-D damping vector for the admittance controller that executes the current action chunk.
        During training, the action critic's value estimates are distilled into the noise critic, which guides the joint SAC update of the noise policy and damping network.
    }
    \label{fig:method}
    \vspace{-0pt}
\end{figure*}

We propose ForceSteer, a force-aware real-world RL framework for contact-rich manipulation with pretrained flow-matching VLA models, which combines force-guided action noise steering with adaptive compliance control.
Historical force feedback guides latent noise initialization for the frozen VLA during action generation, while high-frequency force feedback enables dynamic compliance adaptation during physical execution.
\Cref{sec:method_overview} presents an overview of the ForceSteer framework and its execution and learning workflow.
\Cref{sec:noise_steering} describes the force-guided block-wise autoregressive noise steering mechanism and its dual-critic SAC training.
\Cref{sec:adaptive_compliance} presents the adaptive compliance controller with force-conditioned damping adaptation.
\Cref{sec:force_aware_reward} introduces the force-aware reward design that balances task completion and contact safety.
\Cref{sec:human_in_the_loop} details the human-in-the-loop intervention handling and dual-buffer off-policy training scheme.

\subsection{Overview}
\label{sec:method_overview}

For flow-matching-based VLA models, the initial noise \(n \sim \mathcal{N}(0,I)\) provides a scheme for steering action generation, as modifying the noise can influence the resulting action \(a\) while keeping the pretrained VLA parameters frozen~\cite{wagenmaker2025steering}.
As shown in~\cref{fig:method}, we freeze the base VLA as a fixed noise-to-action generator and learn lightweight auxiliary policies around its action generation and execution process.
At each decision step, the steering policy conditions on visual features, proprioceptive states, and a recent force/torque history to predict a latent noise vector for the frozen VLA generator.
Then the VLA maps this noise to a full action horizon and executes its prefix as the current action chunk.
To make execution responsive to contact dynamics, a separate damping network estimates a 6-D virtual damping vector from the same recent force/torque history, and the action chunk is executed through a compliance controller.
The steering and damping policies are optimized with reinforcement learning using task completion rewards, force-aware regularization, and human intervention data.

\subsection{Force-guided Autoregressive Noise Steering}
\label{sec:noise_steering}

\textit{Force/Torque History Encoding.}
Contact-rich tasks require the steering policy to infer interaction states that are not fully observable from vision alone.
To capture these states, we augment the network's observation space with recent force/torque measurements.
Rather than depending exclusively on single-frame readings, a history of force/torque measurements is fused alongside the visual and proprioceptive states.
We denote the policy observation as \(o_t=(v_t, q_t, w_{t-L+1:t})\), where \(v_t\) is the visual observation, \(q_t\) is the proprioceptive state, and \(w_{t-L+1:t}=(w_{t-L+1}, \ldots, w_t)\) is a recent force/torque history window with \(L=20\).
Each wrench \(w_t=[F_t^\top,\tau_t^\top]^\top \in \mathbb{R}^{6}\) contains the gravity-compensated 3-D force \(F_t\) and 3-D torque \(\tau_t\).
We encode \(w_{t-L+1:t}\) with a temporal convolutional network (TCN)~\cite{bai2018empirical}, and concatenate the resulting wrench-history feature with the visual and proprioceptive features before noise prediction.
This multimodal representation allows the steering policy to use recent contact dynamics when selecting latent-noise perturbations.

\textit{Block-wise Autoregressive Noise Prediction.}
The latent noise to be steered is high-dimensional because it spans the flattened full action horizon predicted by the base VLA.
Predicting the full noise vector in a single forward pass therefore makes RL optimization difficult, as the actor must directly search over a large continuous noise space.
To reduce this difficulty, we adopt an autoregressive formulation that constructs the full noise vector progressively.
However, a naive autoregressive design that predicts the noise step by step would introduce a long prediction horizon and large computational overhead.
We therefore perform autoregressive prediction at the block level rather than the finest noise-step level.
Let the full latent noise for one action horizon be flattened into a vector \(n \in \mathbb{R}^{D}\).
We split \(n\) into \(K\) consecutive fixed-size blocks, denoted as \(n=[b_1,\ldots,b_K]\).
The actor predicts these blocks autoregressively:
{\small \begin{equation}
        b_k \sim \pi_\phi(\cdot \mid o_t, b_{<k}), \quad k=1,\ldots,K,
        \label{eq:ar_noise_prediction}
    \end{equation}}\ignorespaces
where \(b_{<k}\) denotes the previously predicted noise blocks.
For the actor, a causal Transformer~\cite{melnychuk2022causal} is employed because its masking mechanism prevents future information leakage, which is essential for autoregressive generation.
For the critic, a Transformer encoder~\cite{vaswani2017attention} is used to aggregate the sampled block sequence for value evaluation.

\textit{SAC Training with Noise Aliasing.}
Training uses the Soft Actor-Critic (SAC) backbone~\cite{haarnoja2018soft}, with a noise-aliasing critic design inspired by DSRL~\cite{wagenmaker2025steering}.
Our dual-critic architecture uses an action critic to evaluate the generated action and a noise critic to transfer this value signal back to the latent-noise policy.
In our setting, the auxiliary actor outputs \(u_t=(n_t,B_t)\), where \(n_t\) is the steered latent noise and \(B_t\) is the damping vector predicted by the independent damping network.
Both critics take \(B_t\) as an input, so the same off-policy RL objective optimizes the autoregressive steering policy and the damping network.

\subsection{Adaptive Compliance Control}
\label{sec:adaptive_compliance}

In order to realize tunable compliance for contact tasks and thereby boost stability, safety, and task success, we extend the robot's action space through the integration of compliance control.

\textit{Admittance-based Action Execution.}
We execute the VLA-generated action chunk through an admittance controller based on a virtual mass-damper-stiffness model.
The VLA action sequence provides a reference trajectory, and \(x_{\text{ref}} \in \mathbb{R}^{6}\) denotes the current reference pose from this trajectory.
The admittance controller computes a corrected end-effector pose \(x \in \mathbb{R}^{6}\) from the reference trajectory and the measured wrench \(w=[F^\top,\tau^\top]^\top \in \mathbb{R}^{6}\), governed by
\(M\ddot{x} + B\dot{x} + K(x-x_{\text{ref}}) = w - w_{\text{target}}\),
where \(w_{\text{target}}\) is the target wrench.
\(M \in \mathbb{R}^{6 \times 6}\), \(B \in \mathbb{R}^{6 \times 6}\), and \(K \in \mathbb{R}^{6 \times 6}\) denote the virtual inertia, damping, and stiffness matrices, respectively.
In practice, these matrices are typically configured as diagonal to decouple the dynamics across different Cartesian degrees of freedom.
Adjusting these coefficients allows for the realization of diverse compliance interaction behaviors.

\textit{Force-conditioned Damping Adaptation.}
The damping parameter is the key compliance variable that allows the controller to adapt to different contact stages.
The need for dynamic damping arises from the stage-dependent contact dynamics of manipulation tasks.
A fixed damping setting must compromise among free-space motion, probing contact, and sustained insertion, and can therefore become either overly resistive or insufficiently dissipative in some stages.
During free-space motion, a small damping coefficient preserves responsiveness and avoids unnecessarily slowing down the VLA-generated motion.
During the probing or pre-contact alignment stage, a moderate damping coefficient helps dissipate contact perturbations while preserving enough compliance for the robot to retreat and retry after misalignment.
During insertion or tight assembly, a larger damping coefficient helps overcome frictional resistance under sustained contact and suppresses oscillatory motion.

We use a separate damping network to dynamically estimate the virtual damping vector.
Given the recent force/torque history \(w_{t-L+1:t}\), the network outputs a 6-D diagonal damping vector \(B_t \in \mathbb{R}^{6}\), which defines the diagonal entries of the virtual damping matrix in the admittance controller.
This design separates latent action steering from low-level compliance adaptation: the steering policy controls the VLA noise, while the damping network adjusts the physical interaction response according to recent contact feedback.
During execution, \(B_t\) is updated at each control step using the latest force/torque history, allowing the controller to respond within the execution of an action chunk.
During learning, the sampled \(B_t\) is stored with the executed transition and used as an input to both critics, so the damping network is optimized by the same off-policy RL objective as the steering policy.

\subsection{Force-aware Reward Function Design}
\label{sec:force_aware_reward}

The reward function is designed to encourage gentle and stable physical interactions.

\textit{Sparse Task Reward.}
We use a sparse task reward to encourage efficient task completion.
At each non-terminal step, the policy receives \(r_{\text{task}}=-1\).
At the terminal step, \(r_{\text{task}}=0\) if the task succeeds and \(r_{\text{task}}=-1\) otherwise.

\textit{Force-aware Contact Regularization.}
We add force-aware regularization terms to discourage excessive contact force and oscillatory execution.
Any wrench component exceeding its threshold incurs a penalty defined by the negative squared excess:
{\small \begin{equation}
        r_{\text{mag}} =
        - \lambda_F \max(\|F_t\| - F_{\text{th}}, 0)^2
        - \lambda_\tau \max(\|\tau_t\| - \tau_{\text{th}}, 0)^2,
        \label{eq:reward_force_magnitude}
    \end{equation}}\ignorespaces
where \(F_t\) and \(\tau_t\) represent the gravity-compensated force and torque at time \(t\), \(F_{\text{th}}\) and \(\tau_{\text{th}}\) are tolerance thresholds, and \(\lambda_F\) and \(\lambda_\tau\) are their respective penalty weights.
Furthermore, to suppress system oscillations potentially induced by sub-optimal admittance control parameters, two additional regularization terms are incorporated.
Specifically, abrupt wrench variations between consecutive frames and the kinematic jerk of the end-effector serve as explicit indicators of oscillation.
We penalize these behaviors using the following terms:
{\small \begin{equation}
        r_{\text{diff}} =
        - \lambda_{\Delta F} \|F_t - F_{t-1}\|^2
        - \lambda_{\Delta \tau} \|\tau_t - \tau_{t-1}\|^2,
        \label{eq:reward_force_difference}
    \end{equation}
    \begin{equation}
        r_{\text{jerk}} = - \lambda_{\text{jerk}} \|\dddot{x}_t\|^2,
        \label{eq:reward_jerk}
    \end{equation}}\ignorespaces
where the first two terms denote the discrete temporal differences of force and torque, \(\dddot{x}_t\) represents the jerk, defined as the third time derivative of the corrected end-effector pose, and \(\lambda_{\Delta F}\), \(\lambda_{\Delta \tau}\), and \(\lambda_{\text{jerk}}\) are their respective scaling weights.
The total reward is defined as:
{\small \begin{equation}
        r_t = r_{\text{task}} + r_{\text{mag}} + r_{\text{diff}} + r_{\text{jerk}}.
        \label{eq:total_reward}
    \end{equation}}\ignorespaces

\subsection{Human in the Loop}
\label{sec:human_in_the_loop}

Inspired by the HIL-SERL framework~\cite{luo2025precise}, we use human intervention as a safety mechanism during real-world RL training.
When the robot enters an unsafe or unproductive state, an operator can take over execution and provide corrected robot actions.
This mechanism mainly serves to reduce unsafe exploration and to provide additional corrected transitions for off-policy training.

\textit{Action-chunk Intervention Handling.}
Because the policy outputs action chunks, human intervention must also handle the unfinished part of the currently executing chunk.
Human operators can take over the control authority of the manipulator at any time using teleoperation devices, such as a 3D SpaceMouse.
Upon detecting human intervention, the system suspends the execution of the policy-predicted actions and switches to tracking the operator's real-time commands.
Given that the policy predicts trajectories in the form of action chunks, discrepancies between the policy outputs and human commands can lead to abrupt kinematic motions.
To avoid this issue, any human intervention invalidates the remainder of the current action chunk, which is then discarded and not executed.
After the intervention ends, the system queries the steering policy again from the latest observation and generates a new action chunk.

\textit{Intervention-aware Replay Buffers.}
To preserve the distinction between autonomous rollouts and corrected intervention data, we maintain two separate replay buffers.
The online buffer stores trajectories executed by the current policy, where the stored action is the robot action generated by the frozen VLA from the steered latent noise together with the damping vector \(B_t\) used during compliant execution.
The demo buffer stores trajectories executed by human operators during intervention, using the same robot action representation and the corresponding damping vector recorded at the intervention state.
Therefore, both buffers provide off-policy transition data for training the action critic \(Q^A(o_t,a_t,B_t)\).
The noise critic \(Q^W\) can then benefit from these corrected action-level transitions through distillation from \(Q^A\), without requiring an inverse mapping from executed robot actions back to latent noise.
By sampling from both buffers during training, the method uses human corrections to improve value estimation while keeping policy optimization in the latent noise space.

\section{Experiments}
\label{sec:experiments}

We evaluate ForceSteer on five real-world contact-rich manipulation tasks that cover low-contact assembly and sustained-force insertion, using both task success rate and peak contact force to measure execution reliability and interaction safety.
The experiments compare ForceSteer with the corresponding base VLA and representative imitation-learning, real-world RL, and VLA-RL baselines, followed by ablations that isolate the effects of force-aware autoregressive steering, adaptive compliance control, and reward design.

\subsection{Experimental Setups}

\textit{Hardware Platform.}
We use a Monte bimanual robot, with each arm consisting of a 7-DoF xArm equipped with a wrist-mounted RGB-D camera and a 6-axis force/torque sensor mounted on the end-effector flange.
Data are collected using a head-mounted camera and the corresponding wrist camera.
The force/torque measurements are gravity-compensated before being used for policy observations, compliance execution, reward computation, and the MaxF metric.
All methods are evaluated using the same robot platform, sensing setup, and task success criteria.

\begin{figure*}[t]
    \centering
    \includegraphics[width=0.95\textwidth]{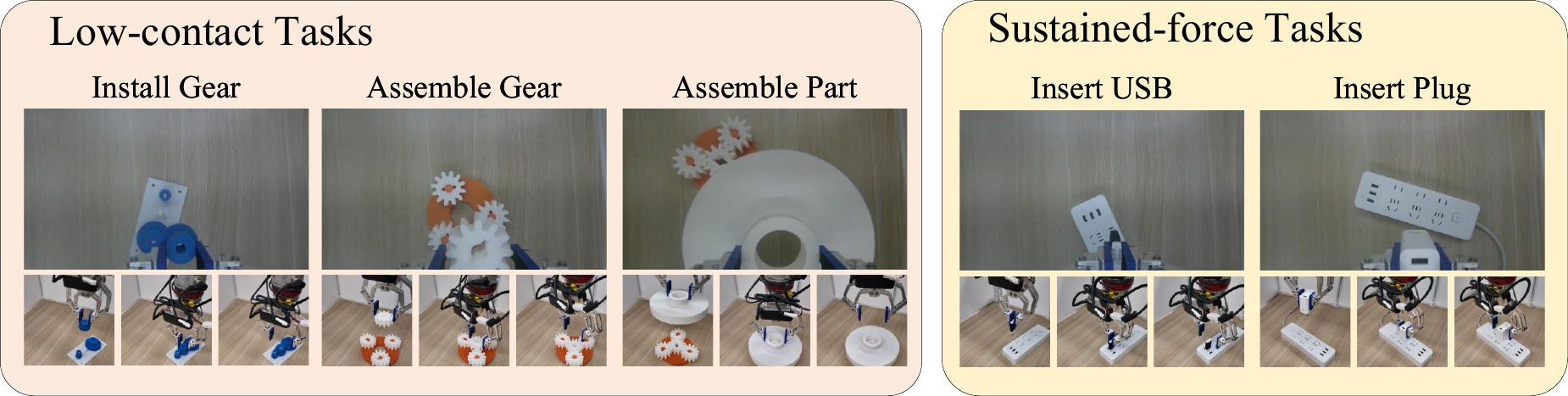}
    \caption{Illustration of the real-world high-precision and contact-rich tasks considered in our experiments: install gear, assemble gear, assemble part, insert USB, and insert plug. The first three are low-contact assembly tasks that require precise alignment while avoiding excessive contact forces, and the last two are sustained-force insertion tasks that require maintaining sufficient contact force after alignment.}
    \label{fig:tasks}
    \vspace{-0pt}
\end{figure*}

\textit{Experimental Tasks.}
We evaluate our method on five real-world precision manipulation tasks: installing gear, assembling gear, assembling part, inserting USB, and inserting plug, as shown in~\cref{fig:tasks}.
These tasks cover common part-assembly and insertion scenarios, all of which require millimeter-level precision and reliable reasoning about contact states.
We treat the first three as low-contact tasks, where the robot must complete the assembly without generating excessive contact forces.
The last two are sustained-force insertion tasks, where successful execution requires the robot to apply force deliberately.

\textit{Base Models and Compared Methods.}
For low-contact assembly, we use ForceVLA~\cite{yu2025forcevla} with a zero target wrench, \(w_{\text{target}}=0\), to encourage force-aware behavior while minimizing unnecessary contact forces.
For sustained-force insertion, we use TA-VLA~\cite{zhang2025tavla} and set the force component of \(w_{\text{target}}\) to its predicted force.
Accordingly, the base VLA row in~\cref{tab:evaluation_results} refers to the task-specific base model used in each setting.
We compare against the imitation-learning baselines \(\pi_0\)~\cite{black2024pi0}, \(\pi_{0.5}\)~\cite{black2025pi05}, ForceVLA~\cite{yu2025forcevla}, and TA-VLA~\cite{zhang2025tavla}, as well as HIL-SERL~\cite{luo2025precise}.
We also evaluate DSRL~\cite{wagenmaker2025steering} with \(\pi_0\), ForceVLA, and TA-VLA as base models, and RLT~\cite{xu2026rlt} with \(\pi_{0.5}\) as its base model.

\textit{Evaluation Metrics.}
We report success rate (SR), which measures whether the robot completes the specified objective within a trial, and average peak contact force (MaxF), computed by taking the maximum gravity-compensated contact-force magnitude in each trial and averaging it across trials.
Lower MaxF is preferred for low-contact assembly, while sustained-force insertion requires sufficient force after alignment.
MaxF therefore serves as a diagnostic safety metric, whereas SR remains the primary measure of task performance.

\textit{Implementation Details.}
During real-world reinforcement learning, we freeze the base VLA and optimize only the lightweight noise-steering policy, critics, and damping network.
The robot operates at \qty{30}{\Hz}.
The base VLA predicts an action horizon and dimension of \num{32}, with action chunks of length \num{20}.
Unless otherwise noted, each success rate is averaged over 30 real-robot trials.

\subsection{Evaluation Results}

\begin{table*}[tbp]
    \centering
    \begin{threeparttable}
        \caption{Evaluation results on real-world contact-rich tasks. We report success rates (SR) for all tasks and average peak forces (MaxF) averaged over all trials. The Base VLA row uses ForceVLA for low-contact tasks and TA-VLA for sustained-force tasks. For low-contact tasks, lower MaxF indicates reduced unintended impact. For sustained-force insertion tasks, MaxF is reported as a diagnostic statistic rather than a primary lower-is-better metric, since successful insertion requires sufficient contact force.}
        \label{tab:evaluation_results}
        \small
        \setlength{\tabcolsep}{0.5pt}
        \begin{tabular}{c@{\hspace{1pt}}cccccccccc}
            \toprule
            \multirow{3}{*}[-1.6ex]{Method} & \multicolumn{6}{c}{Low-contact tasks} & \multicolumn{4}{c}{Sustained-force tasks}                                                                                                                                                                                                                              \\
            \cmidrule(lr){2-7} \cmidrule(lr){8-11}
                                            & \multicolumn{2}{c}{Install Gear}      & \multicolumn{2}{c}{Assemble Gear}         & \multicolumn{2}{c}{Assemble Part} & \multicolumn{2}{c}{Insert USB}  & \multicolumn{2}{c}{Insert Plug}                                                                                                                      \\
            \cmidrule(lr){2-3} \cmidrule(lr){4-5} \cmidrule(lr){6-7} \cmidrule(lr){8-9} \cmidrule(lr){10-11}
                                            & SR \(\uparrow\)                       & MaxF (\unit{\N}) \(\downarrow\)           & SR \(\uparrow\)                   & MaxF (\unit{\N}) \(\downarrow\) & SR \(\uparrow\)                 & MaxF (\unit{\N}) \(\downarrow\) & SR \(\uparrow\)      & MaxF (\unit{\N}) & SR \(\uparrow\)     & MaxF (\unit{\N}) \\
            \midrule
            Base VLA                        & \succrate{80.0}                       & \num{18.0}                                & \succrate{20.0}                   & \num{22.9}                      & \succrate{23.3}                 & \num{34.1}                      & \succrate{40.0}      & \num{18.6}       & \succrate{73.3}     & \num{16.7}       \\
            Ours                            & \bestsuccrate{100.0}                  & {\bfseries\num{7.2}}                      & \bestsuccrate{50.0}               & {\bfseries\num{11.7}}           & \bestsuccrate{60.0}             & {\bfseries\num{14.6}}           & \bestsuccrate{100.0} & \num{20.1}       & \bestsuccrate{96.7} & \num{20.3}       \\
            \bottomrule
        \end{tabular}
    \end{threeparttable}
    \vspace{-0pt}
\end{table*}

\textit{Overall Performance.}
The experimental results are summarized in~\cref{tab:evaluation_results}.
Across all five tasks, ForceSteer improves the average success rate from \qty{47.3}{\percent} to \qty{81.3}{\percent}.
On the three low-contact tasks, the average SR increases from \qty{41.1}{\percent} to \qty{70.0}{\percent}, while the average MaxF decreases from \qty{25.0}{\N} to \qty{11.2}{\N}. Specifically, success on install gear, assemble gear, and assemble part improves from \succrate{80.0} to \succrate{100.0}, from \succrate{20.0} to \succrate{50.0}, and from \succrate{23.3} to \succrate{60.0}, respectively.
These results indicate better contact handling during assembly.
For sustained-force insertion, SR increases from \succrate{40.0} to \succrate{100.0} on insert USB and from \succrate{73.3} to \succrate{96.7} on insert plug.
Since these tasks require sustained force after alignment, we use SR as the primary measure of performance.

\begin{table}[tbp]
    \centering
    \begin{threeparttable}
        \caption{Comparison with other methods.}
        \label{tab:comparison_results}
        \begin{tabular}{ccc}
            \toprule
            Method               & Assemble Part       & Insert USB           \\
            \midrule
            \(\pi_0\)            & \succrate{23.3}     & \succrate{23.3}      \\
            \(\pi_{0.5}\)        & \succrate{33.3}     & \succrate{30.0}      \\
            ForceVLA             & \succrate{23.3}     & \succrate{33.3}      \\
            TA-VLA               & \succrate{23.3}     & \succrate{40.0}      \\
            HIL-SERL             & \succrate{0.0}      & \succrate{0.0}       \\
            DSRL w/ \(\pi_0\)    & \succrate{13.3}     & \succrate{3.3}       \\
            DSRL w/ ForceVLA     & \succrate{40.0}     & \succrate{50.0}      \\
            DSRL w/ TA-VLA       & \succrate{23.3}     & \succrate{30.0}      \\
            RLT w/ \(\pi_{0.5}\) & \succrate{23.3}     & \succrate{73.3}      \\
            Ours                 & \bestsuccrate{60.0} & \bestsuccrate{100.0} \\
            \bottomrule
        \end{tabular}
    \end{threeparttable}
    \vspace{-0pt}
\end{table}

\textit{Comparison with Existing Methods.}
As shown in~\cref{tab:comparison_results}, ForceSteer achieves the highest SR on both comparison tasks, outperforming all VLA imitation-learning, real-world RL, and VLA-RL baselines.
Unlike the VLA imitation-learning methods, ForceSteer uses real-world RL feedback to improve beyond offline demonstrations, while force-aware rewards and compliant execution help regulate contact during interaction.
ForceSteer also outperforms all DSRL variants, including in matched-base comparisons. On assemble part, ForceSteer outperforms DSRL with ForceVLA when both methods use ForceVLA as the base model; on insert USB, it outperforms DSRL with TA-VLA when both use TA-VLA.
These matched-base results suggest that force-history conditioning, block-wise autoregressive noise prediction, and adaptive compliance control contribute to the performance gains by combining contact-aware latent steering with force-aware action execution.
RLT with \(\pi_{0.5}\) performs well on insert USB but does not improve performance on assemble part, whereas ForceSteer achieves the highest SR on both tasks.
HIL-SERL fails to complete either task. This result is consistent with the difficulty of propagating sparse terminal rewards over long-horizon interactions when using a single-step policy under high-frequency control.

\subsection{Ablation Study}

To identify which components drive the observed gains, we ablate ForceSteer's two main mechanisms: force-aware autoregressive latent steering and adaptive compliant execution with force-aware rewards.

\begin{table}[bp]
    \vspace{-0pt}
    \centering
    \begin{threeparttable}
        \caption{Ablation study on autoregressive force-aware steering. We report SR and MaxF; MaxF is averaged over all trials.}
        \label{tab:ablation_force_aware_steering}
        \setlength{\tabcolsep}{4pt}
        \begin{tabular}{ccccc}
            \toprule
            \multirow{2}{*}[-0.8ex]{Method} & \multicolumn{2}{c}{Assemble Part} & \multicolumn{2}{c}{Insert USB}                                            \\
            \cmidrule(lr){2-3} \cmidrule(lr){4-5}
                                            & SR \(\uparrow\)                   & MaxF (\unit{\N}) \(\downarrow\) & SR \(\uparrow\)      & MaxF (\unit{\N}) \\
            \midrule
            w/o autoregressive              & \succrate{50.0}                   & \num{16.0}                      & \succrate{83.3}      & \num{19.2}       \\
            w/o transformer                 & \succrate{43.3}                   & \num{15.0}                      & \succrate{80.0}      & \num{23.2}       \\
            w/o historical force            & \succrate{53.3}                   & {\bfseries\num{14.2}}           & \succrate{90.0}      & \num{20.5}       \\
            Ours                            & \bestsuccrate{60.0}               & \num{14.6}                      & \bestsuccrate{100.0} & \num{20.1}       \\
            \bottomrule
        \end{tabular}
    \end{threeparttable}
    \vspace{-0pt}
\end{table}

\textit{Ablation on force-aware autoregressive steering.}
\Cref{tab:ablation_force_aware_steering} evaluates three components of the steering policy: autoregressive noise prediction, the Transformer architecture, and historical force conditioning.
Removing autoregressive prediction reduces SR from \succrate{60.0} to \succrate{50.0} on assemble part and from \succrate{100.0} to \succrate{83.3} on insert USB.
The drop suggests that block-wise prediction helps optimize the high-dimensional noise space while preserving temporal dependencies.
Replacing the Transformer with an MLP further reduces SR to \succrate{43.3} and \succrate{80.0}, suggesting that sequence modeling is important for coordinating consecutive noise blocks.
Removing historical force conditioning lowers SR to \succrate{53.3} and \succrate{90.0}, indicating that recent contact feedback provides information beyond vision and proprioception.
Overall, the ablation results show that all three components contribute to the performance of force-conditioned block-wise autoregressive steering.

\begin{table}[tbp]
    \centering
    \begin{threeparttable}
        \caption{Ablation study on compliance control, including compliance execution, dynamic damping adjustment, and force-aware reward regularization. We report SR and MaxF; MaxF is averaged over all trials.}
        \label{tab:ablation_compliance_control}
        \setlength{\tabcolsep}{3.5pt}
        \begin{tabular}{cc@{\hspace{2pt}}cc@{\hspace{2pt}}c}
            \toprule
            \multirow{2}{*}[-0.8ex]{Method} & \multicolumn{2}{c}{Assemble Part} & \multicolumn{2}{c}{Insert USB}                                            \\
            \cmidrule(lr){2-3} \cmidrule(lr){4-5}
                                            & SR \(\uparrow\)                   & MaxF (\unit{\N}) \(\downarrow\) & SR \(\uparrow\)      & MaxF (\unit{\N}) \\
            \midrule
            w/o compliance control          & \succrate{20.0}                   & \num{24.1}                      & \succrate{43.3}      & \num{15.8}       \\
            w/o dynamic adjustment          & \succrate{23.3}                   & \num{18.6}                      & \succrate{63.3}      & \num{22.0}       \\
            w/o reward regularization       & \succrate{40.0}                   & \num{15.3}                      & \succrate{83.3}      & \num{18.4}       \\
            Ours                            & \bestsuccrate{60.0}               & {\bfseries\num{14.6}}           & \bestsuccrate{100.0} & \num{20.1}       \\
            \bottomrule
        \end{tabular}
    \end{threeparttable}
    \vspace{-0pt}
\end{table}

\textit{Ablation on compliance control.}
\Cref{tab:ablation_compliance_control} examines the effects of compliant execution, online damping adjustment, and force-aware reward regularization.
On assemble part, removing compliance control reduces SR from \succrate{60.0} to \succrate{20.0} and increases MaxF from \qty{14.6}{\N} to \qty{24.1}{\N}.
These results suggest that compliant execution helps correct contact errors while limiting excessive forces during low-contact assembly.
Using fixed damping also yields lower SR than dynamic adjustment on both tasks, with \succrate{23.3} versus \succrate{60.0} on assemble part and \succrate{63.3} versus \succrate{100.0} on insert USB. This suggests that adapting damping across different stages of alignment and insertion is beneficial.
Removing reward regularization reduces SR to \succrate{40.0} and \succrate{83.3}, indicating that force-aware rewards provide a useful training signal during contact.
Overall, the ablation results show that compliant execution, adaptive damping, and force-aware reward regularization each contribute to performance.

\subsection{Qualitative Analysis of Dynamic Damping}
\label{sec:dynamic_damping_analysis}

\begin{figure}[t]
    \centering
    \includegraphics[width=\columnwidth]{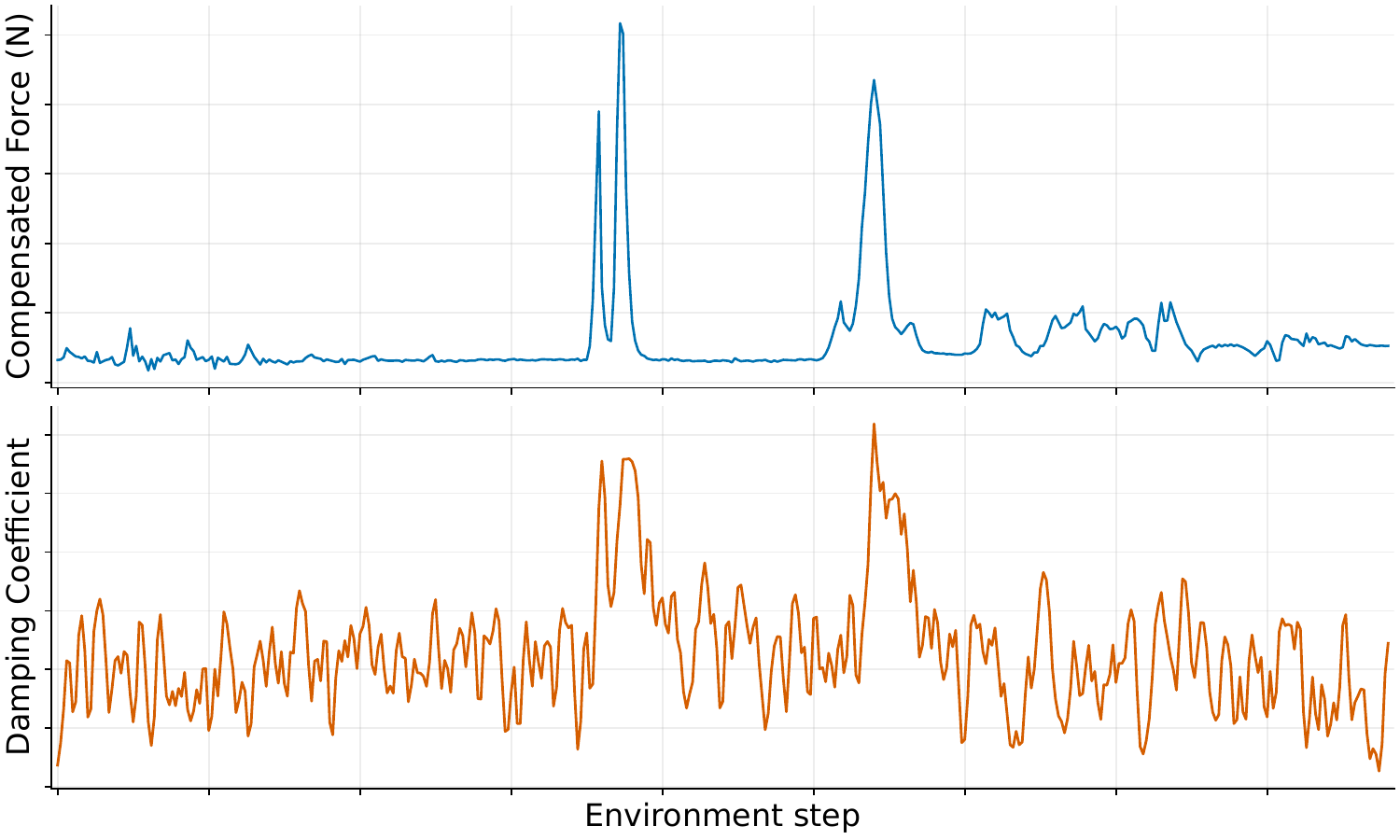}
    \caption{
        Dynamic damping during an insertion trial.
        The top and bottom panels show the gravity-compensated force magnitude \(\lvert F_z\rvert\) and the predicted damping coefficient \(B_z\) along the insertion axis, respectively.
        The predicted damping coefficient varies with force magnitude.
    }
    \label{fig:dynamic_damping}
    \vspace{-0pt}
\end{figure}

To analyze the effect of dynamic damping, we take the insertion direction (\(z\)-axis) as an example and plot the gravity-compensated axial force magnitude \(F_z\) and the predicted damping coefficient \(B_z\) during an insertion trial in~\cref{fig:dynamic_damping}.
At initial contact, a collision due to misalignment increases the contact force, and \(B_z\) rises as well.
As insertion proceeds, friction produces another force peak, and \(B_z\) rises again before gradually decreasing as the force drops.
This behavior suggests that ForceSteer adjusts damping as contact conditions change.
Increasing the damping coefficient under larger contact forces or torques can help stabilize the manipulation.

\section{Conclusion}
\label{sec:conclusion}

We presented ForceSteer, a force-aware real-world reinforcement learning framework for improving flow-matching-based VLA models in contact-rich manipulation.
Instead of fine-tuning the full base VLA, ForceSteer freezes the pretrained generator and improves its behavior through force-conditioned latent-noise steering, block-wise autoregressive noise prediction, and adaptive compliance execution.
By incorporating recent force/torque histories into both noise steering and damping adaptation, the framework couples high-level VLA action priors with contact-sensitive low-level control.
Experiments on five real-world assembly and insertion tasks show that ForceSteer consistently improves task success rates, increasing the average success rate from \qty{47.3}{\percent} to \qty{81.3}{\percent}, while substantially reducing peak interaction forces on low-contact assembly tasks.
Ablation studies indicate that historical force conditioning, autoregressive noise modeling, dynamic compliance adjustment, and joint force-aware reward regularization contribute to the observed task performance.

\bibliographystyle{IEEEtran}
\bibliography{refs}

\end{document}